\documentclass{article}
\usepackage{microtype}
\usepackage{graphicx}
\usepackage{subcaption}
\usepackage{booktabs,array}
\newcommand{\turnmimictablestyle}{%
  \small
  \setlength{\tabcolsep}{4pt}%
  \renewcommand{\arraystretch}{1.08}%
  \setlength{\heavyrulewidth}{.78pt}%
  \setlength{\lightrulewidth}{.42pt}%
  \setlength{\cmidrulewidth}{.38pt}%
  \setlength{\aboverulesep}{.36ex}%
  \setlength{\belowrulesep}{.48ex}}
\AddToHook{env/table/begin}{\turnmimictablestyle}
\AddToHook{env/table*/begin}{\turnmimictablestyle}
\usepackage{multirow}
\usepackage[hyperfootnotes=false]{hyperref}

\usepackage[preprint]{icml2027}
\usepackage{amsmath,amssymb,mathtools,amsthm}
\usepackage[capitalize,noabbrev]{cleveref}
\icmltitlerunning{TurnMimic: Preserving Hand Trajectories During Humanoid Turns}
\begin{document}
\makeatletter
\icml@noticeprintedtrue
\makeatother
\twocolumn[
\hypersetup{pdftitle={TurnMimic: Preserving Hand Trajectories During Humanoid Turns},pdfauthor={Mingyu Ma, Zejian Kang, Rui Qian, Boyang Shen, Xiantao Lin, Zekai Chen, Kai Zheng, Xiangru Huang},pdfsubject={Robotics preprint}}
\thispagestyle{plain}
\begin{minipage}{\textwidth}
\centering
{\fontsize{16.4}{19}\selectfont TurnMimic: Preserving Hand Trajectories During Humanoid Turns\par}
\medskip
{\fontsize{12}{15}\selectfont
Mingyu Ma$^{1,*}$\quad Zejian Kang$^{2,3,*}$\quad Rui Qian$^{4}$\quad Boyang Shen$^{5}$\\
Xiantao Lin$^{6}$\quad Zekai Chen$^{7}$\quad Kai Zheng$^{3}$\quad Xiangru Huang$^{3,\dagger}$\par}
\smallskip
{\small
$^{1}$Northwestern Polytechnical University\quad $^{2}$Zhejiang University\quad $^{3}$Westlake University\\
$^{4}$Fudan University\quad $^{5}$Huazhong University of Science and Technology\\
$^{6}$Southwest Jiaotong University\quad $^{7}$Beijing Institute of Technology\par}
\smallskip
{\small $^{*}$Equal contribution.\qquad $^{\dagger}$Corresponding author.\par
\href{mailto:mamingyu@mail.nwpu.edu.cn}{mamingyu@mail.nwpu.edu.cn}\qquad
\href{mailto:huangxiangru@westlake.edu.cn}{huangxiangru@westlake.edu.cn}\par}
\end{minipage}
\icmlkeywords{Humanoid motion editing, structured prediction, motion retargeting}
{\par\smallskip
\begin{minipage}{\textwidth}\centering\captionsetup{hypcap=false}
\includegraphics[width=\textwidth]{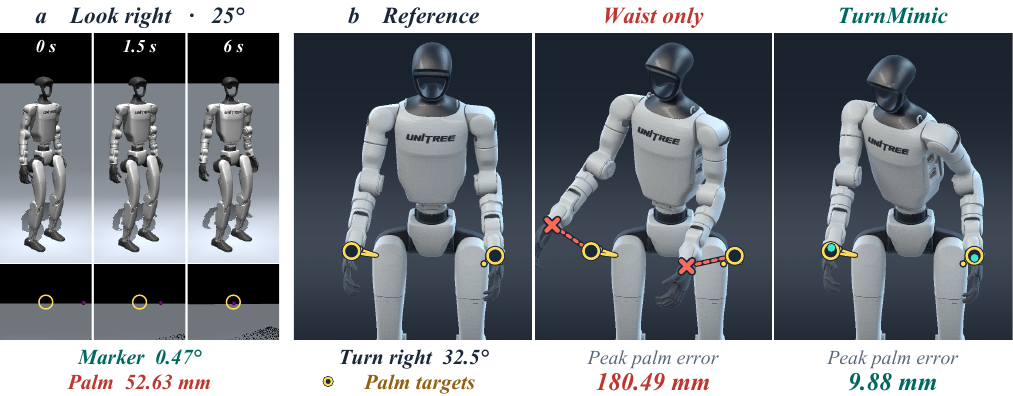}
\captionof{figure}{\textbf{Looking sideways while keeping the hands on course.} (a) Endpoint IK centers the marker, yet the simulated G1 misses the left palm path by 52.63\,mm. (b) For a $32.5^\circ$ turn, waist yaw alone reaches $28.6^\circ$ (crosses) and TurnMimic reaches $31.5^\circ$ (dots). Peak palm drift falls from 180.49 to 9.88\,mm across both hands and 151 samples. Gold traces show the original paths.}\label{fig:teaser}
\end{minipage}
}\vskip 12pt
]

\begin{abstract}
On a humanoid with a fixed neck, looking sideways turns the shoulders and can pull both hands off course. TurnMimic edits the turn to preserve the original hand trajectories. It delays rotation when an arm approaches full extension and adjusts earlier motor commands to compensate for lag. With limited joint access, it selects which joints to move and when. We test a pelvis-supported Unitree G1 in simulation. Each protected palm must stay within 1\,cm and $3^\circ$ of its original pose throughout. At $0.5^\circ$ heading tolerance, TurnMimic solves 350 of 384 large turns, retaining all 317 successes of trajectory IK. On 192 new turns it solves 182 versus 152 even after quadrupling the evaluation cap for trajectory IK. Across five budgets, locking unselected commands raises mean success at $1^\circ$ from 55.12\% to 58.84\% with identical joint and timing choices.
\end{abstract}

\begin{figure*}[t]
 \centering
 \includegraphics[width=\textwidth]{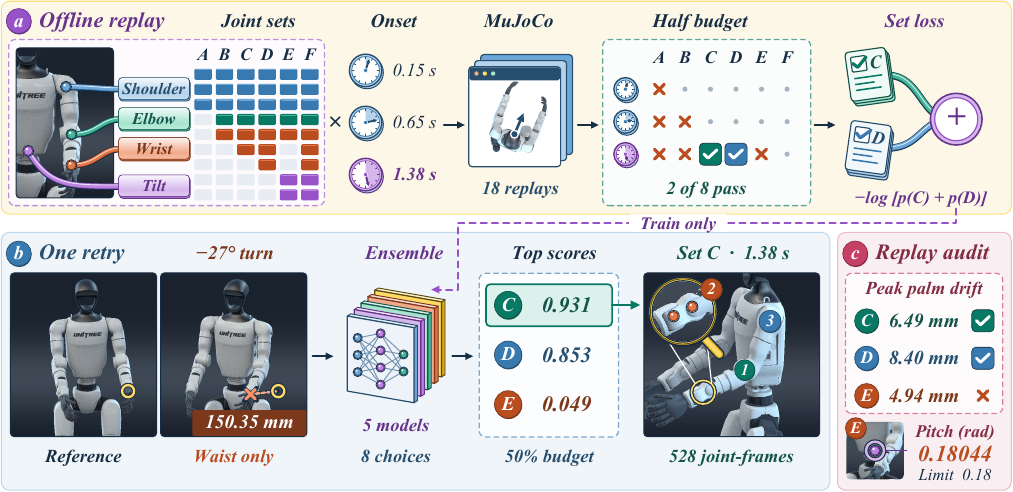}
 \caption{\textbf{Two edits meet the same constraints.} (a) In the unlocked training set, C and D pass at half the nominal budget. Gray dots exceed it. (b) The ensemble picks C, saving 88 joint-frames over D. Gold marks the palm target at 1.68\,s. (c) E has the least palm drift in these three training replays but exceeds the torso pitch limit.}\label{fig:method}
 \end{figure*}
\section{Introduction}
\label{sec:introduction}
A person carrying a tray can glance sideways while keeping the tray on course. On a Unitree G1, the camera turns with the shoulders. One arm can run out of reach midway through the turn, even when inverse kinematics (IK) places the hand correctly at the end (Figure~\ref{fig:teaser}).

Retargeting transfers actions across bodies \citep{RT01,RT03,RT21}. Editors can freeze selected coordinates \citep{ED01,ED07}. Here one robot repeats a motion with a new viewing direction. Each hand must retrace its original path in the room, including the controller's tracking error.

\textbf{When does choosing a better plan help?}
On 1,536 large turns, a selector calibrated on past executions solves 993 requests. Even perfect selection among the seven candidates would solve only 28 more. Changing when the torso turns and how the arms compensate solves 312 requests beyond that ceiling. In 247 of them, every candidate misses the hand path by more than 1\,cm (Figure~\ref{fig:decomp}).

\textbf{TurnMimic} uses the original motion and a waist-only trial to plan one retry. It chooses which joints to adjust and when. On large turns it can delay shoulder rotation until an elbow bends. A model of motor lag identifies earlier commands that can reduce a later error.
\begin{figure*}[t]
 \centering
 \includegraphics[width=\textwidth]{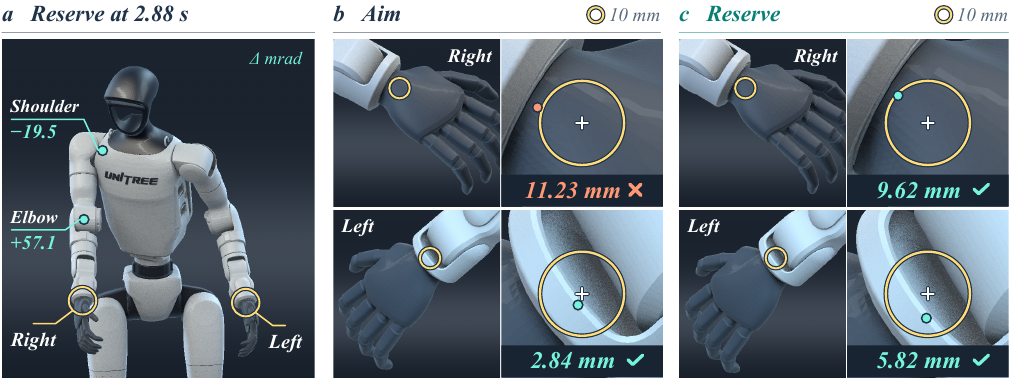}
 \caption{\textbf{Using one hand's spare clearance to help the other.} At 2.88\,s in Figure~\ref{fig:teaser}b, Reserve cuts right palm error from 11.23 to 9.62\,mm. The left palm moves from 2.84 to 5.82\,mm, still within 10\,mm. (a) Changes in right shoulder and elbow commands. (b,c) Crosses mark targets, rings mark tolerances and dots mark palms.}\label{fig:commands}
 \end{figure*}
\section{Related Work}
\label{sec:related}
\paragraph{Motion retargeting.}
GMR and OmniRetarget transfer poses and interactions across bodies \citep{RT09,RT10}. Dynamic retargeting and SPIDER account for physical constraints and contacts \citep{RT15,RT17}. MimicAll varies the body during training \citep{CP02}, and DEFT adapts to arm joint failures \citep{CP18}. We hold the body fixed and vary the joints available to the planner. This lets us measure the value of two torso axes against two wrist axes at equal cost.

\paragraph{Motion editing.}
MotionFix pairs original and edited motions \citep{ED04}. TAME edits across skeletons \citep{ED07}. In UniMoFlow, editing a hand can disrupt support during crawling \citep{ED06}. TRACE distinguishes preserving encoded coordinates from preserving positions in the world \citep{ED01}. RedirectMimic trains a controller on edited references \citep{RedirectMimic2026}. We compare two executions by the same controller at matched times, so a hand that follows the right path too late still incurs error.

\paragraph{Learning from execution.}
SuperMimic trains a tracker through a differentiable model of simulator transitions \citep{SuperMimic2026}. SemPhys uses semantic feedback on executed motion to adapt a generator \citep{RT04}. ConstrainedMimic and CoFiT filter commands for physical feasibility \citep{NV01,NV02}. TurnMimic keeps the tracker fixed and differentiates its local response to motor commands. The resulting sensitivities link each palm error to earlier commands at the waist and arms.

\section{Turning While Preserving Hand Motion}
\label{sec:problem}
We execute the original commands $u^0$ to record the reference trace $y^0$. From the same initial state, G1 must turn through a signed angle $\alpha$ while preserving the world-frame poses of the left palm, right palm or both. The main task supplies $\alpha$. A separate camera experiment estimates it from images.

\paragraph{What can change?}
Waist yaw supplies the turn. A choice $v=(M,w)$ permits additional joints $M$ to move during window $w$. Its cost $C_v$ counts one joint-frame per permitted axis and sample. Outside these permissions, each non-yaw joint must track its original angle within $0.02$\,rad.

\paragraph{What counts as success?}
A retry passes ($J_v=1$) if it holds the requested heading for the final half-second, preserves hand and foot motion and foot contacts throughout, and respects the joint limits. Invalid references count as failures.

\paragraph{How much can selection recover?}
Let $B$ contain requests solved by at least one plan in a fixed bank, $S\subseteq B$ those solved by a selector and $F$ those solved by replanning. Executing every candidate offline gives the ceiling $|B|$. With one retry per request, the gain from replanning is
\begin{equation}
 |F|-|S|=|B\setminus S|+|F\setminus B|-|B\setminus F|.
 \label{eq:coverage}
\end{equation}
The first term counts missed opportunities within the bank. The last two count requests gained and lost by changing the plans themselves.

\section{TurnMimic}
\label{sec:method}
A waist-only trial reveals when the hands drift. Under a budget, the cover selector chooses joints and a start time. With full access, we use Arc for $|\alpha|\ge27^\circ$ under a $36^\circ$ yaw limit. The turn starts at 0.65\,s. Torso tilt and protected-arm commands can change from 0.53\,s. The ensemble handles other requests.

\begin{figure*}[t]
\begin{minipage}[t]{\columnwidth}
\centering
\includegraphics[page=1,width=\linewidth]{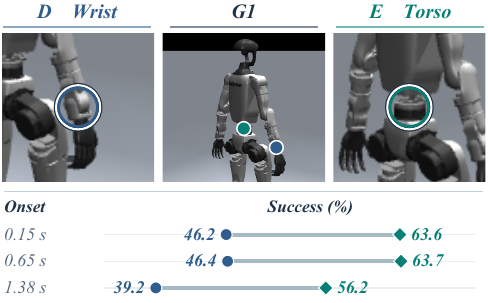}
\caption{\textbf{Torso tilt or wrist rotation?} With five axes in common, adding torso roll and pitch beats adding wrist pitch and roll at all three onsets. Each comparison uses the same 2,048 requests before command locking.}\label{fig:audit}
\end{minipage}\hfill
\begin{minipage}[t]{\columnwidth}
\centering
\includegraphics[page=2,width=\linewidth]{figures/figure28_mechanisms.pdf}
\caption{\textbf{What all seven plans miss.} Each column is one new success for Reach on split C. In 247 of 312 columns, even the best palm position error exceeds 10\,mm. Darker orange denotes larger errors.}\label{fig:decomp}
\end{minipage}
\end{figure*}

\subsection{Choosing joints and a start time}
\label{sec:budgets}
Six joint sets and three onsets give 18 possible edits (Figure~\ref{fig:method}). Commands may start 120\,ms before the turn. For one hand, set C allows three shoulder axes, the elbow and two wrist axes. Starting the turn at 1.38\,s allows changes from 1.26\,s, costing $6\times88=528$ joint-frames. Starting later saves frames but leaves less time to compensate.

\paragraph{Learning from all successful edits.}
To label an edit, we fit 51 command knots with 24 gradient steps through a frozen model of the tracker, then execute the result in MuJoCo. Two edits in Figure~\ref{fig:method} pass. Training on C alone would penalize D. Choosing the smallest palm error would favor E, which violates the torso tilt limit.

Let $A_b$ be the affordable choices at budget $b$ and $S_b$ those that also pass. Given logits $\ell_v$, we maximize the probability of selecting any successful choice by minimizing
\begin{equation}
 L_b=-\log\frac{\sum_{v\in S_b}\exp(\ell_v)}
                      {\sum_{v\in A_b}\exp(\ell_v)}.
 \label{eq:budget}
\end{equation}
When $S_b$ is empty we skip this term. All edits supervise predictions of success and four errors. Five networks use the reference, turn angle, yaw limit, trial errors and a geometric preview. The ensemble penalizes disagreement and cost (Appendix~\ref{app:solverdetails}).

\paragraph{A smaller search under a budget.}
For each budget and hand count we find the smallest subset of edits that includes a success for every solvable training request. We call this subset the \emph{cover}. A tree model ranks its members by predicted success and risk of violating each constraint. A cost-aware variant admits cheaper edits when confidence is high (Appendix~\ref{app:cover29}).

\paragraph{Enforcing the choice.}
A solver can use an unselected waist axis to stabilize the torso and inadvertently move that axis beyond its $0.02$\,rad allowance. We keep only yaw and the selected joint-frames in a diagonal mask $D_v$. We apply it to the initial plan and each proposed update $\tilde u$,
\begin{equation}
 u=u^0+D_v(\tilde u-u^0).
 \label{eq:lock}
\end{equation}
This locks the commands. Mechanical coupling can still move the joints, so we check their angles during execution.

\subsection{Retiming the turn}
\label{sec:path}
When the elbow is straight, a wrist rotation can reorient the palm but offers little extra reach (Appendix~\ref{app:projection}). \emph{Reach} shifts part of the turn to times when the elbow bends. It adjusts the heading schedule, torso tilt and arm angles together. At each knot it solves for the waist yaw that produces the scheduled heading under the new tilt. Timing adjustments vanish before the final hold.

Stopping slightly short of the requested angle reduces shoulder travel. Reach compares up to five such offsets after compensating for motor lag. \emph{Aim} favors smaller offsets when heading accuracy matters.

\subsection{Correcting palm errors before they peak}
\label{sec:forecast}
In Figure~\ref{fig:commands}, a $0.01$\,rad change in the yaw command at 1.14\,s has its largest predicted effect on the palms 220\,ms later. \emph{Reserve} propagates changes in joint angles and velocities through a linearized tracker. The palm Jacobian converts them into changes in hand pose.

Index each palm, time and error type by $i$. Let $r_i$ be the correction needed and $J_i x$ the predicted effect of changing command knots by $x$. We express translation in units of 1\,cm and rotation in units of $3^\circ$. We solve
\begin{equation}
 \min_x\ \sum_{i\in\mathcal I} [\|r_i-J_i x\|_2-\rho]_+^2+\mathcal P(x).
 \label{eq:tube}
\end{equation}
At each linearization we update $\mathcal I=\{i:\|r_i\|_2>0.52\}$. With $[a]_+=\max(0,a)$, a residual below $\rho$ incurs no tracking cost. This lets one hand use spare clearance to help the other. $\mathcal P$ penalizes large updates and physical violations.

\paragraph{Resolving errors between knots.}
\emph{Extended} adds a clearance penalty and denser knots. \emph{Priority} favors tighter heading accuracy when feasible. \emph{Arc} refreshes the command Jacobian every 20\,ms and updates inertia and bias forces every 2\,ms. \emph{Linear} uses a coarser forecast.

\paragraph{Uncertain motor response.}
Let $(w,a)$ scale the waist and arm gains. \emph{Paired} fits one update $x$ to both $(1,1)$ and $(.95,.95)$ in Equation~\eqref{eq:tube}. \emph{Crossed} adds $(.95,1)$ and $(1,.95)$. We require the update to pass every fitted forecast and preserve nominal heading accuracy.

For residual slopes $s_w,s_a$, a shared gain change of size $\epsilon$ shifts the linearized residual by at most $\epsilon|s_w+s_a|$. Independent changes allow $\epsilon(|s_w|+|s_a|)$. Thus opposite slopes can hide a failure when both gains change together (Appendix~\ref{app:cross}).

\begin{table*}[!t]
\centering
\caption{\textbf{Ranking seven plans versus replanning.} Each split has 1,536 requests at $1^\circ$. We test 12 adapted rules alone and after a feasibility filter on A. Columns A--C add a common task cost to those rules. $\Delta$ counts passes relative to the seven-plan ceiling on C. Bold marks the best rates per block.}
\label{tab:lit}
\setlength{\tabcolsep}{2.55pt}
\renewcommand{\arraystretch}{1.13}
\newcommand{\twosources}[2]{\ensuremath{\vcenter{\offinterlineskip\hbox{\strut#1}\hbox{\strut#2}}}}
\begin{tabular*}{\textwidth}{@{\extracolsep{\fill}}llrrrrrrr@{}}
\toprule
& & \multicolumn{2}{c}{\textbf{Success on A (\%)}} & \multicolumn{3}{c}{\textbf{Success (\%)}} & \multicolumn{2}{c@{}}{\textbf{Passes on C}}\\
\cmidrule(lr){3-4}\cmidrule(lr){5-7}\cmidrule(l){8-9}
\textbf{Method} & \textbf{Criterion} & Alone & Filtered & A & B & C & Total & $\Delta$\\
\midrule
OmniRetarget~\citep{RT10} & Mesh deformation & 22.33 & 53.97 & \textbf{62.96} & 62.63 & \textbf{64.19} & 986 & -35\\
DynaRetarget~\citep{RT11} & State tracking & \textbf{59.77} & \textbf{61.98} & 62.89 & \textbf{62.76} & 64.13 & 985 & -36\\
DDR~\citep{RT15} & Skeleton shape & 22.20 & 53.97 & 62.89 & 62.57 & 64.06 & 984 & -37\\
NMR~\citep{RT16} & Reconstruction & 23.31 & 54.23 & 62.83 & 62.70 & 64.06 & 984 & -37\\
GMR~\citep{RT09} & Pose matching & 22.33 & 54.23 & \textbf{62.96} & 62.57 & 64.00 & 983 & -38\\
\addlinespace[1pt]
\twosources{SuperMimic~\citep{SuperMimic2026}}{BeyondMimic~\citep{BeyondMimic2026}} & Body kernels & 22.33 & 54.17 & \textbf{62.96} & 62.50 & 63.93 & 982 & -39\\
\addlinespace[1pt]
MimicAll~\citep{CP02} & Body and joints & 22.20 & 53.91 & 62.89 & 62.57 & 63.93 & 982 & -39\\
SPIDER~\citep{RT17} & State trajectory & 22.33 & 53.26 & 62.89 & 62.50 & 63.93 & 982 & -39\\
BeyondRetarget~\citep{RT20} & Bone directions & 22.20 & 53.78 & 62.83 & 62.57 & 63.80 & 980 & -41\\
\addlinespace[1pt]
\twosources{IKMR~\citep{RT22}}{Human2Humanoid~\citep{RT07}} & Four endpoints & 21.16 & 56.25 & 62.89 & 62.43 & 63.80 & 980 & -41\\
\addlinespace[1pt]
TRACE~\citep{ED01} & Palm drift, P95 & 55.66 & 61.46 & 62.89 & 62.43 & 63.80 & 980 & -41\\
ULTRA~\citep{RT18} & Teacher reward & 22.14 & 53.52 & 62.83 & 62.57 & 63.74 & 979 & -42\\
\midrule
TabM~\citep{Gorishniy2025TabM} & Trained classifier & -- & -- & 63.48 & 62.83 & 64.39 & 989 & -32\\
Sum of errors & Six task errors & -- & -- & 62.89 & 62.43 & 63.80 & 980 & -41\\
TurnMimic Calibrated & Forecast calibration & -- & -- & \textbf{64.00} & \textbf{63.48} & \textbf{64.65} & 993 & -28\\
\midrule
Seven-plan ceiling & Best per request & -- & -- & 66.08 & 65.69 & 66.47 & 1,021 & 0\\
\midrule
TurnMimic Reach & Retiming and yaw & -- & -- & 85.48 & 86.00 & 86.78 & 1,333 & +312\\
TurnMimic Extended & Motor response & -- & -- & \textbf{94.99} & \textbf{95.38} & \textbf{94.34} & 1,449 & +428\\
\bottomrule
\end{tabular*}
\end{table*}

\section{Experiments}
\label{sec:experiments}

\paragraph{Protocol.}
We simulate a torque-limited 29-DoF G1 with a supported pelvis in MuJoCo 3.3.7. Each three-second reference interpolates four poses. All planners get one retry from the same state after a common waist-only trial.

Heading error must stay within $1^\circ$ for the final 0.5\,s ($0.5^\circ$ in strict tests). Palm errors must stay within 1\,cm and $3^\circ$, foot errors within 1\,cm. We check contacts, joints, yaw, tilt ($0.18$\,rad) and unselected motion at the first step and every 20\,ms, or at all 1,500 steps for 500\,Hz tests.

\paragraph{Requests and uncertainty.}
Mixed turns span $7^\circ$--$35^\circ$ with yaw limits of $18^\circ$ or $36^\circ$ ($36^\circ$ for both hands). Large turns span $29^\circ$--$35.5^\circ$ with a $36^\circ$ limit. Each motion yields three requests protecting the left, right or both hands. Letters identify separate sets of motions. The Mixed set contains 1,024 motions and 3,072 requests. We resample whole motions 10,000 times to keep the three outcomes together.

\subsection{How far can ranking get?}
We vary the onset, tilt limit or yaw offset to form six plans and add a seventh with a learned correction. Table~\ref{tab:lit} compares 12 scoring rules adapted from 14 papers on these same forecasts. Two pairs of papers yield identical rankings. We also train TabM and calibrate forecast errors against execution errors on similar development cases (Appendix~\ref{app:adapters}).

On C, the rules disagree on success for 647 requests. Filtering by predicted feasibility reduces this to 174. Adding the six task errors reduces it to 16. Even the best of the 12 recommendations per request solves 990, versus 993 with calibration.

Perfect selection can add only 28 passes (Equation~\ref{eq:coverage}). Reach keeps all 1,021 bank successes and adds 312 (Figure~\ref{fig:decomp}). Splits A--C informed Extended. Table~\ref{tab:primary} tests new motions.

\begin{table*}[!t]
\centering
\caption{\textbf{Success with unselected non-yaw commands locked.} Each budget has equal weight over 3,072 mixed turns. Binary and set losses average five seeds. The last three columns use the full budget. Bold marks the highest success rates (\%) and lowest mean costs.}
\label{tab:choose}
\setlength{\tabcolsep}{2.25pt}
\renewcommand{\arraystretch}{1.19}
\begin{tabular*}{\textwidth}{@{\extracolsep{\fill}}lrrrrrrrrrr@{}}
\toprule
 & \multicolumn{5}{c}{\textbf{Success at $1^\circ$ by budget}} & \multicolumn{2}{c}{\textbf{Across budgets}} & \multicolumn{1}{c}{\textbf{Relaxed}} & \multicolumn{2}{c@{}}{\textbf{Joint-frames}}\\
\cmidrule(lr){2-6}\cmidrule(lr){7-8}\cmidrule(lr){9-9}\cmidrule(l){10-11}
\textbf{Selector} & 35\% & 50\% & 70\% & 85\% & 100\% & Mean & 95\% CI & $5^\circ$ & Permitted & Active\\
\midrule
Validation-fixed & \textbf{21.58} & 60.45 & 66.44 & \textbf{71.45} & 71.06 & 58.20 & $[56.76,59.65]$ & 72.95 & 1,614 & 1,066\\
Geometric preview & \textbf{21.58} & 59.18 & 61.88 & 64.00 & 64.00 & 54.13 & $[52.62,55.67]$ & 65.14 & 863 & 607\\
Boosted trees & 20.54 & 60.58 & 68.52 & 71.19 & 71.13 & 58.39 & $[56.95,59.83]$ & 71.19 & 895 & 604\\
\midrule
Binary loss + errors & 13.62 & 60.70 & 67.99 & 70.46 & 70.39 & 56.63 & $[55.23,58.04]$ & 70.67 & 823 & 566\\
Set loss + errors & 15.20 & 60.80 & 68.16 & 70.70 & 70.62 & 57.10 & $[55.68,58.52]$ & 71.09 & 839 & 575\\
TurnMimic ensemble & 14.97 & 61.00 & 68.33 & 70.80 & 70.80 & 57.18 & $[55.78,58.60]$ & 71.19 & 847 & 578\\
\midrule
Risk score & 15.76 & 61.13 & 68.65 & 70.77 & 70.74 & 57.41 & $[55.98,58.84]$ & 70.74 & \textbf{803} & \textbf{553}\\
TurnMimic cover & \textbf{21.58} & \textbf{61.20} & \textbf{68.91} & 71.29 & \textbf{71.22} & \textbf{58.84} & $[57.41,60.29]$ & \textbf{73.08} & 1,440 & 947\\
TurnMimic cost-aware & 17.22 & \textbf{61.20} & \textbf{68.91} & 71.29 & \textbf{71.22} & 57.97 & $[56.56,59.39]$ & 71.42 & 933 & 650\\
\bottomrule
\end{tabular*}
\end{table*}
\begin{figure*}[t]
 \centering
 \includegraphics[width=\textwidth]{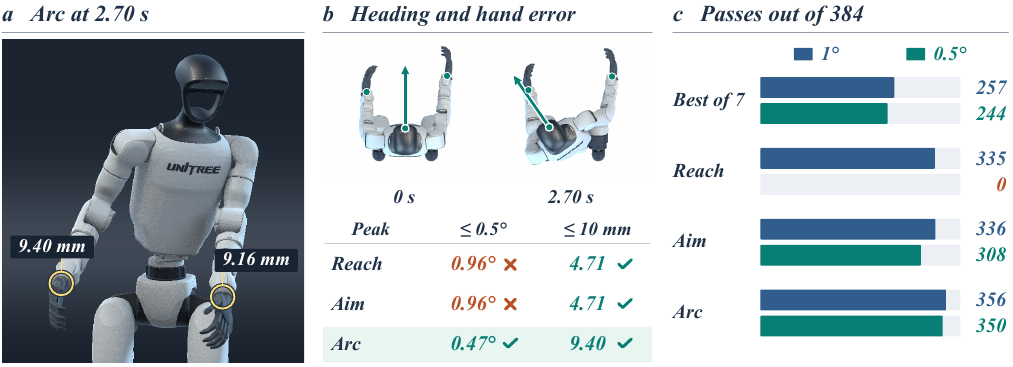}
 \caption{\textbf{Tighter heading accuracy leaves less room for hand motion.} (a,b) Labels show instantaneous errors on G1 and peak errors below each overhead view. Reach and Aim issue identical commands in this two-hand trial (1265000). (c) We check each trajectory at both tolerances on M at 500\,Hz.}\label{fig:accuracym}
 \end{figure*}

\begin{figure*}[t]
 \centering
 \includegraphics[width=\textwidth]{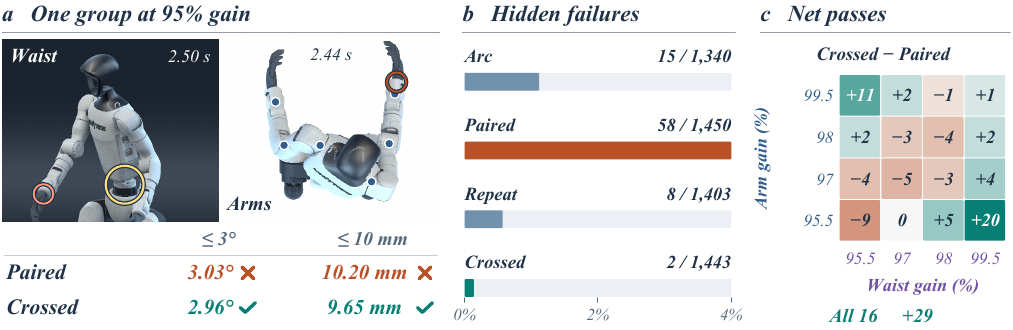}
 \caption{\textbf{Slowing one joint group exposes errors that a uniform slowdown hides.} (a) With Paired in trial 1253005, reducing waist gain alone pushes palm rotation past $3^\circ$. Reducing arm gain alone pushes displacement past 10\,mm. (b) Failures among turns that pass both uniform tests. (c) Net gains on L at $1^\circ$ and 500\,Hz, with 1,536 requests per setting. The last count requires all 16 settings.}\label{fig:gaincurve}
 \end{figure*}
\begin{table*}[!t]
\centering
\caption{\textbf{One retry at 500\,Hz.} Wins and losses compare the last row of each block against each alternative at $0.5^\circ$ on large turns (M, 384 requests and N, 192) and $1^\circ$ on mixed turns (O, 192). Differences are in percentage points with 95\% intervals per comparison. Bold counts include ties.}
\label{tab:primary}
\setlength{\tabcolsep}{2.5pt}
\begin{tabular*}{\textwidth}{@{\extracolsep{\fill}}llrrrrrrrr@{}}
\toprule
& & \multicolumn{2}{c}{\textbf{Passes}} & \multicolumn{4}{c}{\textbf{Last row vs.\ each alternative}} & \multicolumn{2}{c}{\textbf{Planning (s)}}\\
\cmidrule(lr){3-4}\cmidrule(lr){5-8}\cmidrule(l){9-10}
Set & Planner & $0.5^\circ$ & $1^\circ$ & Wins & Losses & $\Delta$ (pp) & 95\% CI & Mean & P95\\
\midrule
\textbf{M} & Seven-plan ceiling & 244 & 257 & 106 & 0 & +27.60 & [22.66, 32.55] & -- & --\\
 & Mink QP~\citep{mink32} & 233 & 236 & 117 & 0 & +30.47 & [25.52, 35.42] & 0.29 & 0.49\\
 & Trajectory IK (80 max) & 317 & 323 & 33 & 0 & +8.59 & [5.47, 11.98] & 1.53 & 2.49\\
 & \textbf{TurnMimic Arc} & \textbf{350} & \textbf{356} & \multicolumn{4}{c}{Reference} & 1.57 & 10.05\\
\midrule
\textbf{N} & Seven-plan ceiling & 111 & 115 & 71 & 0 & +36.98 & [29.69, 44.27] & -- & --\\
 & Mink QP~\citep{mink32} & 103 & 104 & 79 & 0 & +41.15 & [34.38, 47.40] & 0.26 & 0.35\\
 & Trajectory IK (80 max) & 152 & 156 & 30 & 0 & +15.62 & [9.90, 21.88] & 1.35 & 1.82\\
 & Trajectory IK (320 max) & 152 & 159 & 30 & 0 & +15.62 & [9.90, 21.88] & 4.75 & 8.50\\
 & Extended & 175 & 180 & 7 & 0 & +3.65 & [1.04, 6.77] & 0.84 & 3.17\\
 & Linear & 181 & 182 & 1 & 0 & +0.52 & [0.00, 1.56] & 1.23 & 5.26\\
 & \textbf{TurnMimic Arc} & \textbf{182} & \textbf{184} & \multicolumn{4}{c}{Reference} & 1.35 & 5.29\\
\midrule
\textbf{O} & Mink QP~\citep{mink32} & 137 & 137 & 20 & 1 & +9.90 & [5.73, 14.06] & 0.21 & 0.34\\
 & Trajectory IK (80 max) & 146 & 147 & 9 & 0 & +4.69 & [2.08, 7.81] & 1.14 & 1.81\\
 & Ensemble alone & 136 & 138 & 18 & 0 & +9.38 & [5.73, 13.02] & 0.31 & 0.47\\
 & Ensemble + Extended & 152 & \textbf{156} & 0 & 0 & 0.00 & [0.00, 0.00] & 0.43 & 1.19\\
 & Full + Arc & \textbf{153} & \textbf{156} & 0 & 0 & 0.00 & [0.00, 0.00] & 0.51 & 1.32\\
 & Trees + Arc & \textbf{153} & \textbf{156} & 0 & 0 & 0.00 & [0.00, 0.00] & 0.52 & 1.32\\
 & \textbf{TurnMimic routed} & \textbf{153} & \textbf{156} & \multicolumn{4}{c}{Reference} & 0.51 & 1.32\\
\bottomrule
\end{tabular*}
\end{table*}
\begin{figure*}[t]
 \centering
 \includegraphics[width=\textwidth]{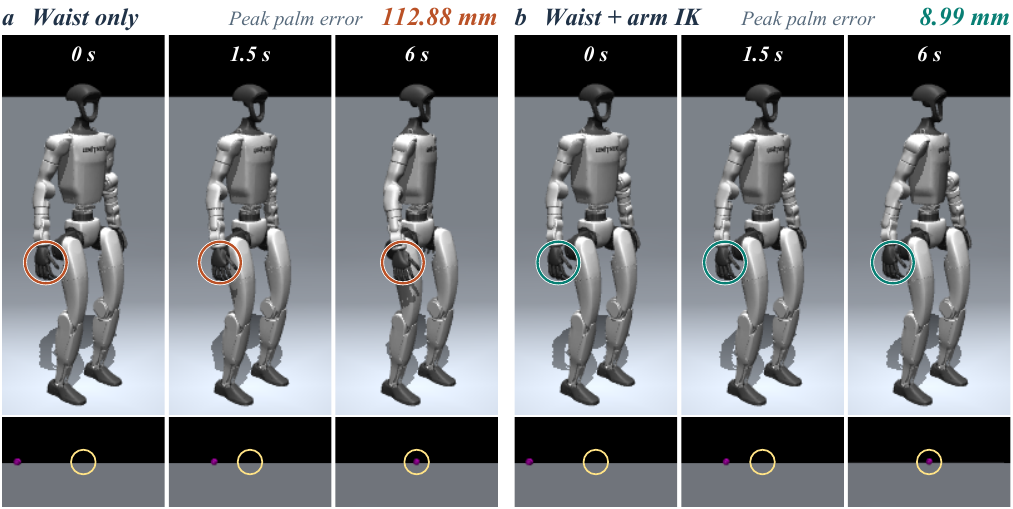}
 \caption{\textbf{Both turns center the target. Arm compensation cuts peak drift from 112.88 to 8.99\,mm.} A free-standing G1 turns $25^\circ$ to its left in simulation (81017). Colored circles track the near hand. Gold rings mark the $5^\circ$ tolerance in the camera view. Peaks cover both hands over six seconds.}\label{fig:vision26}
 \end{figure*}

\subsection{Which joints should move?}
At equal cost, replacing two wrist axes with torso tilt gains 1,073 passes and loses 14 in 6,144 pairs (Figure~\ref{fig:audit}). Tilt moves the shoulder and changes the reach required.

\paragraph{Holding decisions fixed.}
We train on 256 motions and tune on 80. Each budget caps cost at a fraction of the largest edit for that request. We freeze each selector's choices and refit with Equation~\eqref{eq:lock} (Table~\ref{tab:choose}). A non-yaw joint-frame counts as active if its angle differs from the reference by more than $0.02$\,rad.

Locking raises the cover's mean success from 55.12\% to 58.84\%. It gains 573 passes and loses one. In 572 of those gains, a joint had moved too far outside its permitted window. At 35\% budget alone, passes rise from 118 to 663. At full budget and $1^\circ$, the cost-aware rule matches every cover outcome with 35.2\% fewer permitted joint-frames.

\paragraph{New motions.}
The locked cover leads boosted trees by 0.45 points on Mixed (95\% interval $[0.29,0.62]$) and 0.47 points $[-0.10,1.09]$ on 128 fresh motions at 500\,Hz (Q). On Q, locking raises the cover from 1,012 to 1,067 passes in 1,920 decisions. All 55 gains occur at the smallest budget (Appendix~\ref{app:budget32}).

\subsection{When should the torso turn?}
On C, retiming and lag correction together yield 1,262 passes at $1^\circ$. Fixing the schedule costs 99 passes. Omitting lag correction costs 101 (Table~\ref{tab:timingmain}).

\paragraph{Changing timing alone.}
Shifting the yaw ramp on A gains 39 passes and loses 18 ($+1.37$ points $[0.26,2.54]$). Mean time rises from 0.79 to 0.80\,s. Each single-hand test gains 11 net passes. The two-hand test loses one.

\paragraph{How far to turn.}
Reach gains 309 passes and loses one against the original flexible ramp on C, but median peak heading error rises from $0.208^\circ$ to $0.743^\circ$. At $0.5^\circ$ on D, Reach solves none of 1,536 requests. Aim cuts median error to $0.029^\circ$ and solves 1,192 (Table~\ref{tab:strict}).

\subsection{Does modeling motor response help?}
On E, Reserve retains every success of Aim and adds 121 at $1^\circ$ and 202 at $0.5^\circ$. In 117 of the 121 gains, palm displacement falls below 1\,cm (Figure~\ref{fig:reserve}).

\paragraph{Trajectory IK.}
Mink solves one pose at a time. Our trajectory IK baseline adapts pose and smoothness costs from \citet{pyroki32} to fit 120 poses jointly in SciPy. Both have the same joint access and start time as Arc on large turns (Table~\ref{tab:primary}).

At $0.5^\circ$ on M, Arc retains all 317 trajectory IK successes and adds 33. Mean planning time rises by 0.04\,s, while the 95th percentile rises from 2.49 to 10.05\,s. Of the 106 gains over the seven-plan ceiling, 48 involve both hands. In 67, all seven plans exceed the palm position limit (Table~\ref{tab:rep25}).

On N, raising the trajectory IK evaluation cap from 80 to 320 leaves the total at 152 of 192. Arc solves 182. At $0.5^\circ$ and 500\,Hz, Arc gains one pass over Linear on N and 26 on I (2,858 versus 2,832 of 3,072).

\paragraph{Routing mixed turns.}
Routing large turns to Arc adds 18 passes at $1^\circ$ on O. All four variants solve the same 156 requests. After locking on P, routing adds 13 passes. The routed ensemble matches routed full access with 29.04\% fewer permitted joint-frames on 155 shared successes (Appendix~\ref{app:budget32}).

\subsection{Can the waist and arms slow independently?}
On K we require success at 95\%, 97.5\% and 100\% gain. Fitting both extremes adds 104 passes over Arc and costs two nominal passes. Fitting twice at 95\% adds 36 (Table~\ref{tab:gainsmain}).

\paragraph{Unequal gains.}
With Paired, 1,450 of 1,536 requests on L pass both uniform tests. Of these, 58 fail when only one group slows. Crossed keeps all 1,392 successes across the four settings, recovers 47 of the 58 and adds two more (Figure~\ref{fig:gaincurve}).

To separate fitting from checking, we fit both uniform settings twice and check all four combinations. Fitting all four instead gains 46 passes without loss. Both variants trigger 155 updates and take about 2.5\,s per request.

\paragraph{Unseen gains.}
Across 16 interior settings, Crossed gains 0.07 points on average and 1.89 points when all must pass. With independent motor gains it wins six and loses two ($+0.26$ points $[-0.13,0.72]$, Appendix~\ref{app:cross}).

\subsection{Recorded motion and visual tracking}
Only 76 of 384 recorded windows meet the reference checks. Arc solves 179 of 1,152 requests and Priority solves 169. Preparing the references raises validity to 328 windows and passes to 700 and 611. This changes the target itself. The median peak palm shift on edited windows is 4.93\,cm (Table~\ref{tab:motion18}a).

\paragraph{Tracking through occlusion.}
A free-standing G1 can center a target while its hands drift by over 11\,cm (Figure~\ref{fig:vision26}). In 576 scenes, the target must reappear within $5^\circ$ after each of two occlusions. Smaller turns preserve the hands in 566 scenes and raise joint passes from 217 to 239 despite fewer accurate sightings (Table~\ref{tab:motion18}b).

On new spline paths, changing the turn penalty alone gives no net gain. We then supply the predictor with the times at which the target path changes segments. On fresh sets of 288 scenes, passes rise from 45 to 127 with exact times and from 46 to 65 with noisy times (Appendix~\ref{app:vision32}).
\section{Conclusion}
A humanoid can reach the requested heading and still pull a hand off course midway through the turn. On the simulated G1, rotating the shoulders while an elbow is nearly straight can put the palm target out of reach. TurnMimic shifts part of the turn to times when the elbow bends and adjusts earlier motor commands to compensate for tracking lag. At a heading tolerance of $0.5^\circ$, even perfect selection among seven candidate plans could solve only 244 of 384 large turns. With one retry, TurnMimic Arc solved 350, including all 317 solved by trajectory IK.

Under a joint budget, a correction that stabilizes the torso can move a joint outside its allotted time window. TurnMimic locks unselected commands at every update. With joint sets and start times fixed, locking raised mean success at $1^\circ$ from 55.12\% to 58.84\% across five budgets. In 572 of the 573 new successes, the original plan had exceeded the $0.02$\,rad limit on unintended motion. For handovers, the next test is whether preserving both palm trajectories keeps the object stable as grip forces change.

\begingroup
\fontsize{9}{10.5}\selectfont

\endgroup
\clearpage
\appendix
\section{Execution labels and trajectory solvers}
\label{app:solverdetails}

\subsection{Learning from executed edits}

\paragraph{Generating labels.}
We test all 18 edits for each of the three hand conditions on 256 training and 80 validation motions. Turn onsets are 0.15, 0.65 and 1.38\,s. The earliest motor adjustment precedes each onset by 120\,ms. Seven damped Gauss--Newton sweeps fit the executed palm paths over 51 knots. Differences between adjacent corrections carry weight 6. The original solver initialized inertia to zero, so its first correction used velocity alone. We clip to joint limits and refine the commands for 24 Adam steps through three frozen causal convolutional networks. They predict deviations of 17 upper-body coordinates from the executed reference. Each retry starts from the same state. We keep all execution labels, including failures.

\paragraph{Scoring an edit.}
Two SiLU layers of widths 96 and 64 map 108 features to success, preference and four error predictions. Binary cross-entropy, Equation~\eqref{eq:budget} and regression carry weights $1,0.65,0.25$. Only the preference loss skips budgets without successes. Regression covers peak palm displacement, palm rotation, heading error and unintended motion. We train five networks (seeds 151--155) for 900 AdamW steps with batches of 96, weight decay 0.008 and cosine decay from 0.003 to 0.00025. With success probabilities $p_v$ at temperature 1.6 and $c_v=C_v/2416$, the ensemble maximizes
\[
 \overline p_v-0.5\,\mathrm{sd}(p_v)-0.01c_v
\]
over affordable edits.

\subsection{Covering the solvable training requests}
\label{app:cover29}

We pool left and right requests for one hand. For each budget and hand count we enumerate subsets by size. Among minimum covers we prefer more successes, then lower cost.

For each of the last 51 features we add differences from the same joint set at the middle onset and from set F at the same onset. We fit 144 extremely randomized trees (seed 15029, minimum leaf size two, feature fraction 0.58). Targets include $2J-1$ and, for each peak error $z$ divided by its tolerance, $\tanh(6(z-1))$ and $1.5\,\mathbf{1}\{z>1\}$. Score $s$ averages predicted success frequency and the product of predicted compliance frequencies for palm position, rotation, heading, pitch, roll and unintended motion. Let $s_*$ be the maximum over the cover. The cost-aware rule maximizes $s-0.075c_v$ over this winner and cheaper edits scoring at least $\tau$. It admits all cheaper edits if $s_*\le1-\tau$. Validation selected $\tau=1$.

\begin{table*}[!htbp]
\centering
\caption{\textbf{Timing and heading accuracy on C.} All planners use the same joints on 1,536 requests. $\Delta$ counts passes relative to Turn. Retention gives the fraction of $1^\circ$ passes that also meet $0.5^\circ$. Time covers CPU planning and replay.}
\label{tab:timingmain}
\renewcommand{\arraystretch}{1.22}
\begin{tabular*}{\textwidth}{@{\extracolsep{\fill}}llrrrrr@{}}
\toprule
& & \multicolumn{2}{c}{\textbf{Passes at $1^\circ$}} & \multicolumn{2}{c}{\textbf{Passes at $0.5^\circ$}} & \textbf{Time}\\
\cmidrule(lr){3-4}\cmidrule(lr){5-6}\cmidrule(l){7-7}
\textbf{Planner} & \textbf{Turn schedule and correction} & Total & $\Delta$ & Total & Retention (\%) & Mean (s)\\
\midrule
Turn &  Free timing with lag correction & 1,262 & 0 & 0 & 0.00 & 0.61\\
\midrule
Fixed timing & Fixed schedule with lag correction & 1,163 & -99 & 0 & 0.00 & 0.40\\
No lag correction & Free timing without lag correction & 1,161 & -101 & 0 & 0.00 & 0.48\\
Zero offset & Free timing with exact final yaw & 1,158 & -104 & \textbf{1,155} & \textbf{99.74} & 0.39\\
\midrule
Flexible phase & Warp the original yaw ramp & 1,025 & -237 & 986 & 96.20 & 0.97\\
Reach & Rank five paths with inward offsets & \textbf{1,333} & +71 & 0 & 0.00 & 1.72\\
\bottomrule
\end{tabular*}
\end{table*}

\begin{table*}[!t]
\centering
\caption{\textbf{Arc exceeds the best of seven at both tolerances on M.} Success counts at 500\,Hz on 384 requests (128 per hand condition). Wins and losses compare each planner with the requests solved by any of the seven plans at that tolerance. Intervals in percentage points use 97.5\% for planned tests (*) and 95\% otherwise.}
\label{tab:rep25}
\small\renewcommand{\arraystretch}{1.06}
\begin{tabular*}{\textwidth}{@{\extracolsep{\fill}}llrrrrrrr@{}}
\toprule
Tolerance & Planner & Left & Right & Both & Total & Wins & Losses & Difference [interval]\\
\midrule
$1^\circ$ & Best of seven & 99 & 85 & 73 & 257 & -- & -- & -- \\
 & Reach$^*$ & 115 & 112 & 108 & 335 & 78 & 0 & $+20.31\;[15.36,25.52]$ \\
 & Aim & 116 & 112 & 108 & 336 & 79 & 0 & $+20.57\;[16.15,25.01]$ \\
 & Arc & \textbf{120} & \textbf{120} & \textbf{116} & \textbf{356} & 99 & 0 & $+25.78\;[21.09,30.73]$ \\
\midrule
$0.5^\circ$ & Best of seven & 96 & 82 & 66 & 244 & -- & -- & -- \\
 & Reach & 0 & 0 & 0 & 0 & 0 & 244 & $-63.54\;[-68.75,-58.33]$ \\
 & Aim & 111 & 108 & 89 & 308 & 64 & 0 & $+16.67\;[12.76,20.83]$ \\
 & Arc$^*$ & \textbf{119} & \textbf{117} & \textbf{114} & \textbf{350} & 106 & 0 & $+27.60\;[22.13,33.33]$ \\
\bottomrule
\end{tabular*}
\end{table*}
\subsection{Retiming the turn}

Reach uses a cubic ramp $f=3u^2-2u^3$ with normalized time $u$ clipped to $[0,1]$. Given inward offset $b$, timing adjustment $\eta_t$, roll $r_t$ and pitch $p_t$, we compute heading and yaw by
\begin{align*}
 h_t&=h_t^0+f_t(\alpha-\operatorname{sgn}(\alpha)b)+\eta_t,\\
 \psi_t&=h_t-\arctan(\sin r_t\tan p_t).
\end{align*}
We differentiate this substitution in each palm Jacobian. Timing adjustments vanish during the final hold. First and second differences of joint corrections couple 52 knots, one every third frame plus one at hold onset. We solve the banded system, increase penalties on bound violations up to four times and clip. Cubic interpolation and Gaussian smoothing yield 151 poses. Four corrections compensate for predicted tracking lag relative to the reference. Reach compares five paths with offsets of $0.67^\circ$--$0.91^\circ$. Aim first tests offsets of $0.025^\circ$, zero and $0.36^\circ$, in order.

\subsection{A necessary condition for palm reach}
\label{app:projection}

At a hold sample let $x,R$ denote palm reference position and orientation in pelvis coordinates centered at the waist yaw joint. Choose a unit direction $n$ and a point $s_d$ on the shoulder pitch axis, at signed offset $d$ ($|d|\le0.04$\,m) from the point nearest the shoulder roll joint. Let $B_s$ be the largest $n^\top s_d$ over allowed tilts and headings within $1^\circ$ of the target, with yaw computed as above. Tilt is bounded by $0.18$\,rad and restricted axes must stay within $0.02$\,rad of their references.

Let $L$ bound the distance from shoulder roll to wrist pitch and $B_w$ the remaining projection to the palm. In meters,
\begin{align*}
 L={}&\sqrt{0.022023^2+0.183718^2}\\
 &+\sqrt{0.138^2+0.00188791^2+0.010^2},\\
 B_w={}&\max_{\theta,\,\angle(Q,R)\le3^\circ}
 n^\top Q(l+0.046R_z(-\theta)e_x).
\end{align*}
Here $Q$ is the palm orientation, $\theta$ spans a full wrist rotation and $l=(0.0415,\pm0.003,0)^\top$ takes the positive sign on the left. Projecting the chain and allowing 1\,cm palm error gives
\[
 n^\top x\le B_s+\sqrt{0.013831^2+d^2}+L+B_w+0.01.
\]
A strict violation rules out this turn whenever the palm is protected. The bound ignores dynamics.

\subsection{From motor commands to palm errors}

\paragraph{Reserve.}
From Aim we map increments $x$ to command changes $G_tx$ by natural cubic splines with knots at indices $27,33,\ldots,147,150$ and zero change before index 27. Ten 2\,ms steps propagate 17 joint positions and velocities with inertia fixed at the interval midpoint. Let $A_t$ map the current state and $L_t,R_t$ map the two endpoint commands across this interval. The state sensitivity to $x$ obeys
\[
 S_0=0,\qquad S_{t+1}=A_tS_t+L_tG_t+R_tG_{t+1}.
\]
Multiplying the position rows by each palm Jacobian yields $J_i$ in Equation~\eqref{eq:tube}. We subtract the predicted reference response and add the executed reference to cancel shared bias. The first three linearizations use $\rho=0.934$, then $0.970$. Squared excesses for heading, unintended motion, tilt and yaw carry weight 2, command excesses 3 and $\|x\|_2^2$ weight 0.04. Each round allows 36 L-BFGS steps and limits command changes to $0.075$\,rad. We retain contact-free Aim forecasts with peak error $\le0.965$ and heading error below $0.438^\circ$. Otherwise we target $0.482^\circ$ for up to nine linearizations and retry at $0.982^\circ$ if needed.

\begin{figure*}[t]
\centering
\includegraphics[width=\textwidth]{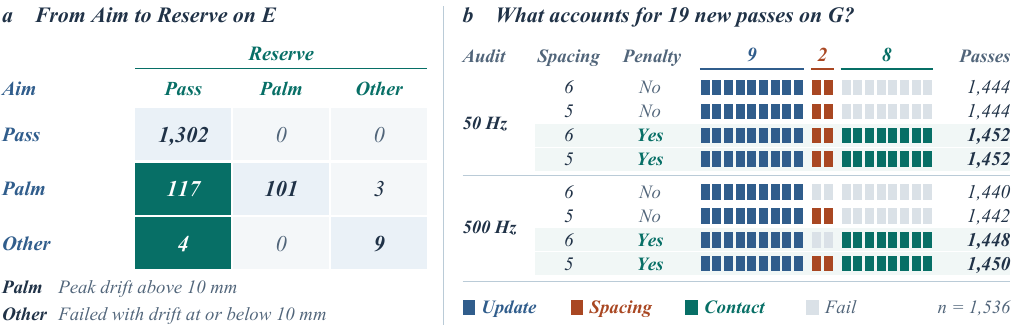}
\caption{\textbf{New successes at $1^\circ$.} (a) On E, Reserve brings palm drift within 10\,mm on 117 of 121 gains over Aim at 50\,Hz. (b) Each column tracks one gain over Reserve on G. Eight require the contact penalty. Two require five-sample knot spacing at 500\,Hz. Totals cover all 1,536 requests.}
\label{fig:reserve}
\end{figure*}

\begin{table*}[!htbp]
\begin{minipage}[t]{\columnwidth}
\centering\small
\caption{\textbf{Precision and contact ablations.} Joint passes out of 1,536 (D--G) or 3,072 (I). At $0.5^\circ$ and 500\,Hz on I, Linear passes 2,832 and Arc passes 2,858.}
\label{tab:strict}
\renewcommand{\arraystretch}{1.109}\setlength{\tabcolsep}{2.3pt}
\begin{tabular*}{\columnwidth}{@{\extracolsep{\fill}}llrrr@{}}
\toprule
 & & \multicolumn{2}{c}{\textbf{50 Hz}} & \textbf{500 Hz}\\
\cmidrule(lr){3-4}\cmidrule(l){5-5}
\textbf{Set} & \textbf{Planner} & $1^\circ$ & $0.5^\circ$ & $1^\circ$\\
\midrule
\multirow{2}{*}{D} & Reach & 1,309 & 0 & 1,308\\
 & Aim & \textbf{1,315} & \textbf{1,192} & \textbf{1,314}\\
\addlinespace[2.2pt]
\multirow{2}{*}{E} & Aim & 1,302 & 1,182 & 1,301\\
 & Reserve & \textbf{1,423} & \textbf{1,384} & \textbf{1,421}\\
\addlinespace[2.2pt]
\multirow{2}{*}{F} & Reserve & 1,434 & 1,406 & 1,434\\
 & Extended & \textbf{1,452} & \textbf{1,408} & \textbf{1,450}\\
\midrule
\multirow{5}{*}{G} & Reserve & 1,433 & 1,392 & 1,431\\
 & 120 ms & 1,444 & 1,392 & 1,440\\
 & 100 ms & 1,444 & 1,392 & 1,442\\
 & 120 ms + contact & \textbf{1,452} & 1,394 & 1,448\\
 & 100 ms + contact & \textbf{1,452} & \textbf{1,395} & \textbf{1,450}\\
\midrule
\multirow{4}{*}{I} & Extended & 2,886 & 2,790 & 2,883\\
 & Priority & 2,890 & 2,831 & 2,883\\
 & Linear & 2,881 & 2,837 & 2,873\\
 & Arc & \textbf{2,932} & \textbf{2,865} & \textbf{2,922}\\
\bottomrule
\end{tabular*}
\end{minipage}\hfill
\begin{minipage}[t]{\columnwidth}
\centering
\caption{\textbf{Recorded motion and visual tracking.} (a) Pass counts before and after reference preparation at $1^\circ$ unless specified. (b) Image requires centering at both reveals. Joint adds hand and physics checks. Error gives mean angular error.}
\label{tab:motion18}
\small
\setlength{\tabcolsep}{2.25pt}
\renewcommand{\arraystretch}{1.115}
\begin{tabular*}{\columnwidth}{@{\extracolsep{\fill}}lrrrr@{}}
\toprule
\multicolumn{5}{@{}l}{\textbf{(a) Recorded motions, 1,152 requests}}\\
\cmidrule{1-5}
\multirow{2}{*}{\textbf{Planner}} & \textbf{Raw} & \multicolumn{3}{c@{}}{\textbf{Prepared}}\\
\cmidrule(lr){2-2}\cmidrule(l){3-5}
 & 500 Hz & 50 Hz & 500 Hz & $0.5^\circ$ 500 Hz\\
\midrule
Aim & 140 & 456 & 449 & 404\\
Reserve & 162 & 539 & 521 & 508\\
\addlinespace[1.5pt]
Extended & 166 & 600 & 582 & 533\\
Priority & 169 & 629 & 611 & 593\\
\addlinespace[1.5pt]
Linear & 169 & 635 & 618 & 603\\
Arc & \textbf{179} & \textbf{742} & \textbf{700} & \textbf{684}\\
\bottomrule[.42pt]
\end{tabular*}
\par\nointerlineskip
\begin{tabular*}{\columnwidth}{@{\extracolsep{\fill}}lrrrr@{}}
\toprule[0pt]
\multicolumn{5}{@{}l}{\textbf{(b) Free-standing tracking, 576 scenes}}\\
\cmidrule{1-5}
\textbf{Turn rule} & Image & Hand & Joint & Error ($^\circ$)\\
\midrule
Pooled & \textbf{280} & 496 & 217 & \textbf{4.83}\\
Smaller turns & 262 & \textbf{566} & 239 & 5.04\\
\addlinespace[1.5pt]
Visible only & 271 & 557 & 237 & 4.94\\
Gap only & 266 & 564 & \textbf{240} & 4.99\\
Both phases & 272 & 555 & 235 & 4.90\\
\bottomrule
\end{tabular*}
\end{minipage}
\end{table*}
\paragraph{Arc.}
Extended penalizes clearance below 2.8\,mm for body pairs within 5\,mm. Priority preserves predicted half-degree successes. Arc retains the 20\,ms sensitivity model but refreshes inertia $M_t$ and bias $b_t$ every $h=0.002$\,s. For damping $D$ and $b_{-1}=b_0$ the update is
\begin{align*}
 \tau_t&=\operatorname{clip}_{\tau_{\max}}
 [K_p(u_t-q_t)-K_dv_t+b_{t-1}],\\
 \Delta v_t&=h(M_t+hD)^{-1}(\tau_t-b_t-Dv_t),\\
 v_{t+1}&=v_t+\Delta v_t,\quad q_{t+1}=q_t+h v_{t+1}.
\end{align*}
This forecast omits contact forces and joint-limit impulses. Arc keeps Priority's half-degree command if its peak normalized error is below 0.947. Otherwise it scores Priority and Extended by the larger of peak normalized error and joint-limit excess divided by $0.001$\,rad, adding one for contact. Among scores at most 0.9995 it favors heading errors within $0.499^\circ$. Outside this band we try up to 12 updates if peak error is below 1.33 and either the score is at most 0.9995 or peak error is below 1.055. Remaining failures can receive 19 updates toward $0.9995^\circ$ at three-sample knot spacing and, if peak error drops below 1.075, 17 toward $0.9998^\circ$ at two-sample spacing. Linear uses the same update rules with a coarser forecast.

\subsection{Independent IK controls}

On large turns both controls share Arc's 0.53\,s command onset, three waist axes and seven joints per protected arm. Mink 0.0.13 \citep{mink32} uses DAQP for up to five differential updates per sample. Trajectory IK adapts pose and smoothness factors from \citet{pyroki32}. A bounded trust-region reflective solver (SciPy 1.17.0, LSMR) jointly fits 120 poses using palm position and orientation, heading, posture and first and second differences. On N we raise only the evaluation cap from 80 to 320. Both controls smooth joint offsets and use inverse dynamics for feedforward compensation.

\begin{table*}[t]
\centering\small
\caption{\textbf{Locking raises joint success for every selector on Mixed.} Original and Locked give mean success (\%) at $1^\circ$. Changes are in percentage points. A decision combines a request, budget and training replicate. Binary loss + errors and Set loss + errors pool five seeds (151--155). Refit counts decisions using a reoptimized plan, including repeated choices.}
\label{tab:lock32}
\begin{tabular*}{\linewidth}{@{\extracolsep{\fill}}lrrrcrrrr@{}}
\toprule
Selector & Original & Locked & $\Delta$ & 95\% CI & Decisions & Won & Lost & Refit\\
\midrule
Validation-fixed & 54.65 & 58.20 & +3.55 & $[3.29,3.82]$ & 15,360 & 545 & 0 & 3,072\\
Geometric preview & 50.16 & 54.13 & +3.96 & $[3.65,4.29]$ & 15,360 & 609 & 0 & 8,059\\
Boosted trees & 55.00 & 58.39 & +3.39 & $[3.14,3.66]$ & 15,360 & 521 & 0 & 6,723\\
\midrule
Binary loss + errors & 54.46 & 56.63 & +2.18 & $[1.96,2.39]$ & 76,800 & 1,671 & 0 & 41,660\\
Set loss + errors & 54.65 & 57.10 & +2.44 & $[2.22,2.67]$ & 76,800 & 1,876 & 1 & 39,541\\
TurnMimic ensemble & 54.77 & 57.18 & +2.41 & $[2.17,2.64]$ & 15,360 & 370 & 0 & 7,727\\
\midrule
Risk score & 54.86 & 57.41 & +2.55 & $[2.31,2.80]$ & 15,360 & 393 & 1 & 9,037\\
TurnMimic cover & 55.12 & 58.84 & +3.72 & $[3.46,4.00]$ & 15,360 & 573 & 1 & 4,206\\
TurnMimic cost-aware & 55.10 & 57.97 & +2.87 & $[2.62,3.12]$ & 15,360 & 442 & 1 & 7,430\\
\bottomrule
\end{tabular*}
\end{table*}

\begin{table*}[!t]
\centering
\caption{\textbf{Locked selectors on Q.} The five budget columns count passes at $1^\circ$ after locking. Original and Locked sum successes across budgets for the same selector. Positive differences favor locking.}
\label{tab:held32}
\begin{tabular*}{\linewidth}{@{\extracolsep{\fill}}lrrrrrrrr@{}}
\toprule
Selector & 35\% & 50\% & 70\% & 85\% & 100\% & Original & Locked & $\Delta$ (pp)\\
\midrule
Validation-fixed & 63 & 222 & 244 & 264 & 265 & 1,003 & 1,058 & +2.86\\
Boosted trees & 61 & 222 & 249 & 263 & 263 & 1,005 & 1,058 & +2.76\\
TurnMimic ensemble & 46 & 220 & 250 & 260 & 261 & 1,000 & 1,037 & +1.93\\
TurnMimic cover & 63 & 223 & 253 & 264 & 264 & 1,012 & 1,067 & +2.86\\
TurnMimic cost-aware & 54 & 223 & 253 & 264 & 264 & 1,012 & 1,058 & +2.40\\
\bottomrule
\end{tabular*}
\end{table*}
\section{Experimental controls}

\subsection{Ranking the same seven forecasts}
\label{app:adapters}

The 12 rules in Table~\ref{tab:lit} score seven 151-frame forecasts. A cubic ramp from 0.65 to 2.39\,s changes torso orientation and waist yaw while preserving limb targets. Four plans start at 0.65\,s. They use a centered turn, a $0.149$\,rad tilt bound with a $0.48^\circ$ inward shift, or limit penalties with and without this shift. Two plans use penalties and the shift at earlier or later onsets. The seventh uses a learned correction. We fixed the rules before generating B and C.

\paragraph{Twelve costs.}
BeyondMimic and SuperMimic use the same kernels for body pose and velocity. MimicAll adds joint kernels. ULTRA combines four errors in one exponential. GMR weights pose errors by link. DynaRetarget scores torso, joint and endpoint states. SPIDER doubles the last joint state. NMR uses absolute errors. IKMR and Human2Humanoid rank squared wrist and ankle displacement identically. TRACE uses the 95th percentile of palm drift. DDR compares skeletal Laplacians, BeyondRetarget compares nine segment directions and OmniRetarget scores a Delaunay mesh and joint changes. Table~\ref{tab:lit} cites each source.

\paragraph{Filtering and calibration.}
Let $z$ collect peak normalized palm position, palm orientation, unintended motion and heading errors plus yaw and tilt penalties. The filter keeps plans with $\max_j z_j\le1$ or all seven if none qualify. Adjusted rules add each cost, rescaled to $[0,1]$ per request, to $\sum_j z_j$ with a weight tuned on 384 development requests.

For each plan, let $e_i$ be the execution error vector minus its forecast. We average $\sigma((1-\max_j(z_j+e_{ij}))/0.2)$ over the 16 nearest forecasts and choose the highest mean. Here $\sigma$ is logistic. Only neighbor search clips features at three. We tune on 32 motions with 96 in the search pool and use all 128 for the final search. TabM uses the same 96/32 split, adds signed angle, protected hands and plan identity, and averages probabilities over 32 members and five seeds.

\begin{table*}[!htbp]
\caption{\textbf{One command must work across motor settings.} Pass counts on 1,536 requests per split at 500\,Hz. Weak reduces upper-body proportional gains by 5\%. Waist and Arms reduce only the named group. Held varies all 17 motors independently. Diag.\ requires both uniform endpoints. The All columns require three settings on K or four corners on L. Left, Right and Both partition All $1^\circ$ on K.}
\label{tab:gainsmain}
\centering\small
\renewcommand{\arraystretch}{1.10}
\begin{tabular*}{\textwidth}{@{\extracolsep{\fill}}lrrrrrrrr@{}}
\toprule
\textbf{K. Matched fit} & Nominal & Weak & 97.5\% & Left & Right & Both & All $1^\circ$ & All $0.5^\circ$ \\
\midrule
Arc & \textbf{1,472} & 1,357 & 1,429 & 463 & 470 & 424 & 1,357 & 1,271 \\
Nominal twice & \textbf{1,472} & 1,363 & 1,429 & 463 & 471 & 429 & 1,363 & 1,273 \\
Weak twice & \textbf{1,472} & 1,393 & 1,437 & 477 & 479 & 437 & 1,393 & 1,299 \\
Paired & 1,470 & \textbf{1,465} & \textbf{1,467} & \textbf{491} & \textbf{496} & \textbf{474} & \textbf{1,461} & \textbf{1,346} \\
\midrule
\textbf{L. Split gains} & Nominal & Weak & Waist & Arms & Held & Diag. & All $1^\circ$ & All $0.5^\circ$ \\
\midrule
Arc & \textbf{1,456} & 1,340 & 1,376 & 1,389 & 1,409 & 1,340 & 1,325 & 1,253 \\
Paired & 1,453 & \textbf{1,455} & 1,416 & 1,416 & 1,443 & \textbf{1,450} & 1,392 & 1,309 \\
Repeat & 1,454 & 1,405 & 1,412 & 1,412 & 1,425 & 1,403 & 1,395 & 1,314 \\
Crossed & 1,455 & 1,446 & \textbf{1,446} & \textbf{1,444} & \textbf{1,447} & 1,443 & \textbf{1,441} & \textbf{1,360} \\
\bottomrule
\end{tabular*}
\end{table*}

\begin{table*}[!t]
\centering
\caption{\textbf{Target reacquisition after two occlusions.} Paired counts list Reduced first and the alternative second on 288 matched scenes per block. Image requires centering at both first sightings. Joint adds all physical checks. Wins, losses and differences are for the alternative relative to Reduced. Within each of the first two blocks, both alternatives use the same scenes.}
\label{tab:camera32}
\begin{tabular*}{\linewidth}{@{\extracolsep{\fill}}llrrrrrrr@{}}
\toprule
Motion & Alternative & Image & Physical & Joint & Won & Lost & $\Delta$ (pp) & 97.5\% CI\\
\midrule
Familiar & Pooled & 145 / 152 & 229 / 199 & 134 / 131 & 11 & 14 & $-1.04$ & $[-4.86,2.43]$\\
 & Horizon & 145 / 152 & 229 / 215 & 134 / 133 & 12 & 13 & $-0.35$ & $[-4.17,3.47]$\\
Spline & Pooled & 55 / 54 & 223 / 209 & 43 / 43 & 7 & 7 & 0.00 & $[-2.78,2.78]$\\
 & Horizon & 55 / 56 & 223 / 214 & 43 / 43 & 9 & 9 & 0.00 & $[-3.125,3.125]$\\
\midrule
Known times & Timing prior & 53 / 145 & 221 / 226 & 45 / 127 & 95 & 13 & $+28.47$ & $[21.53,35.42]$\\
Perturbed times & Timing prior & 56 / 82 & 222 / 221 & 46 / 65 & 43 & 24 & $+6.60$ & $[0.35,12.85]$\\
\bottomrule
\end{tabular*}
\end{table*}
\subsection{Five budgets with fixed selections}
\label{app:budget32}

At half budget, set C in Figure~\ref{fig:method} costs $6\times88=528$ joint-frames. The original solver could also adjust two tilt commands for stabilization. Counting both raises the cost to $8\times88=704$, above the cap of $9\times149/2=670.5$. Charging both axes before selection leaves no successful affordable edit at 35\% on Mixed. To isolate locking we retain the nominal budgets and selections, applying Equation~\eqref{eq:lock} from initialization through refinement.

We refit 7,628 distinct request--edit pairs (sets A--D). The 13,174 using E and F already allow both axes, so we reuse their outcomes (Table~\ref{tab:lock32}). All 3,456 original replays on 96 random motions reproduced the archived errors and labels. Locking reduces median peak unintended motion from 0.0281 to 0.0057\,rad.

P and Q use 64 and 128 new motions at 500\,Hz. Locking removes all 63 ensemble budget overruns on P. On Q it restores compliance outside the permitted joints and times in all 55 cover gains (Table~\ref{tab:held32}). We resample motions 10,000 times, keeping budgets, hands and seeds together. Differences use unrounded rates.

\subsection{Separating gain fitting from acceptance tests}
\label{app:cross}

On K and L we replay each command sequence with different proportional gains on three waist and fourteen arm motors. Leg gains and damping stay fixed. Paired fits 95\% and 100\% gain. Duplicating either endpoint in the objective keeps the acceptance test and 12-iteration limit fixed. On K, 144 requests trigger refinement. Paired gains 68 over fitting the weak endpoint twice with no loss (Table~\ref{tab:gainsmain}).

On L, Repeat and Crossed also check slow waist and slow arms separately. Repeat fits both uniform settings twice. Crossed fits each of the four settings once. Torque saturation and contact can invalidate linear interpolation between settings.

We test all pairs in $\{0.955,0.970,0.980,0.995\}^2$ and 17 independent uniform gains on $[0.95,1]$ per motion. We use 97.5\% intervals for the two planned contrasts (seed 251219).

\subsection{Recorded arms and camera occlusions}
\label{app:vision32}

\paragraph{Reference preparation.}
We sample 24 disjoint windows from each of 16 held-out LAFAN1 recordings retargeted to G1. The same five performers appear in development. We resample 14 arm channels from 30 to 50\,Hz and hold legs and waist nominal. Smoothing contact corrections projected through arm Jacobians yields 252 valid windows at 500\,Hz. Up to eight further steps capped at 0.24\,rad per arm recover 76 more. We use the revised paths as targets and count invalid references and requests over $3^\circ$ beyond the yaw cap as failures (Table~\ref{tab:motion18}a). We resample recordings.

\paragraph{First sightings.}
G1 receives $160\times120$ RGB frames at 10\,Hz for six seconds. After each 0.6--1.0\,s gap we measure bearing error before the next command. Both errors must be within $5^\circ$. Physical checks run at 50\,Hz. Smaller turns (Reduced) preserve the hands in 70 more scenes than Pooled but increase mean error from $4.83^\circ$ to $5.04^\circ$ (Table~\ref{tab:motion18}b).

For splines we draw nine heights uniformly within $\pm14^\circ$ at equal intervals from $-0.3$ to $6.3$\,s. We subtract the initial bearing and cap excursions at $24^\circ$. Horizon reserves speed for the gap and penalizes turns beyond $15^\circ$. All three rules tie on splines (Table~\ref{tab:camera32}).

\paragraph{Predicting where the marker will reappear.}
The timing prior receives nominal knot times and scale. It infers heights from past visible bearings $h$ without observing gap lengths. Let $A$ and $X$ denote the spline bases relative to the initial bearing at observed and future times. With height variance $196/3$ and $\sigma=0.16^\circ$, the forecast is
\begin{align*}
 V&=(A^\top A+3\sigma^2 I/196)^{-1},\\
 \mu&=XVA^\top h,\\
 s_i^2&=\sigma^2(XVX^\top)_{ii}+(1.15^\circ)^2.
\end{align*}
We clip the mean to the angular range and score each heading by its Gaussian probability of centering within $4.5^\circ$. With exact times, the prior adds 82 successes to Reduced. Perturbing each interior time by up to 0.16\,s while retaining the nominal predictor leaves 19 net gains on a fresh block. We resample scenes within camera, motion and hand strata.

\par\medskip
\noindent{\small We used OpenAI Codex to explore research ideas, review prior work, design experiments, develop controllers, analyze rollouts, prepare figures, and draft and revise the paper.\par}
\end{document}